\pdfoutput=1
\def\variant{arxiv}
\providecommand{\variant}{draft}
\def\variantral{ral}
\def\variantarxiv{arxiv}
\newif\ifanon
\ifx\variant\variantral
  \anontrue
  \documentclass[letterpaper, 10 pt, conference]{ieeeconf}
  \IEEEoverridecommandlockouts
  \makeatletter
  \def\bstctlcite#1{\@bsphack\if@filesw\immediate\write\@auxout{\string\citation{#1}}\fi\@esphack}
  \newenvironment{IEEEkeywords}{\begin{keywords}}{\end{keywords}}
  \makeatother
\else
  \documentclass[letterpaper, 10pt, journal]{IEEEtran}
\fi
\usepackage{amsmath, amssymb}
\usepackage{graphicx}
\usepackage{booktabs}
\usepackage{multirow}
\usepackage{xcolor}
\usepackage[hidelinks]{hyperref}
\usepackage{cite}
\usepackage{tikz}
\usetikzlibrary{arrows.meta, positioning, fit, backgrounds, calc}
\definecolor{uamag}{HTML}{B10091}

\newcommand{\run}[1]{\textit{#1}}   %
\newcommand{\repourl}{\url{https://github.com/Cosys-Lab/SpokeSLAM}}

\begin{document}
\bstctlcite{IEEEexample:BSTcontrol}

\title{SpokeSLAM: GNSS-Denied SLAM using the Raw Polar Spokes of a Marine X-Band Radar}

\ifanon
  \author{Authors Withheld for Double-Anonymous Review}
\else\ifx\variant\variantarxiv
  \author{Jan Steckel%
  \thanks{J. Steckel is with Cosys-Lab, Faculty of Applied Engineering, University of Antwerp, 2020 Antwerp, Belgium,
  and with Flanders Make Strategic Research Centre, 3920 Lommel, Belgium (e-mail: jan.steckel@uantwerpen.be).}%
  \thanks{This work has been submitted to the IEEE for possible publication. Copyright may be transferred without
  notice, after which this version may no longer be accessible.}}
\else
  \author{Draft for internal review, \today}
\fi\fi

\maketitle

\begin{abstract}
Marine X-band radar is installed on virtually every commercial vessel, and it keeps working in fog, rain and at
night, which makes it an attractive sensor for navigation when satellite positioning is jammed, spoofed or simply
unavailable. However, existing radar odometry and SLAM methods for ships work on Cartesian radar images at a fixed
range setting, and they struggle with the low update rate and the coarse resolution of these radars. In this paper,
we introduce SpokeSLAM, a GNSS-denied SLAM system that works directly on the raw polar spokes of a marine
X-band radar. It combines a fixed-lag factor-graph smoother with per-spoke motion compensation, dense warping of the raw polar
images, yaw estimation from circular
correlation of azimuth profiles, and the ship compass with an online estimate of its bias, with circular place
recognition and loop closures managed in groups that can be withdrawn. We evaluate the system on nine runs of the REFRACT dataset, covering
241 km and 17.6 hours of coastal and estuary navigation with range settings from 400 m to 27.5 km. With the radar
alone, our odometry has a lower drift than the state of the art in marine X-band radar odometry, also in two
range-adaptive variants, on seven of the nine runs, and with the ship compass it has a lower drift and ATE than all
baselines on all nine runs, as the only method that keeps track on all of them. In addition, the system relocalizes the vessel in the map of
another run without any prior position. Half of the start points relocalize within 6.6\,km, and no first relocalization is at a wrong place.
\end{abstract}


\section{Introduction}

Ships rely on satellite navigation for nearly every task that involves position, from route keeping and collision
avoidance to docking. The vulnerability of global navigation satellite systems (GNSS) to jamming and spoofing has
become a practical concern for maritime traffic \cite{dagdilelis2022cyber}. A navigation system that keeps working
when GNSS fails needs a sensor that is already on board, works in all weather, and sees far enough to find structure
in the environment. The marine X-band radar fits this description well. The Safety of Life at Sea convention requires
it on passenger ships and on cargo vessels above 300 gross tons \cite{jang2026xfactor}, and many smaller vessels carry
one as well.

\begin{figure}[t]
  \centering
  \includegraphics[width=0.72\columnwidth]{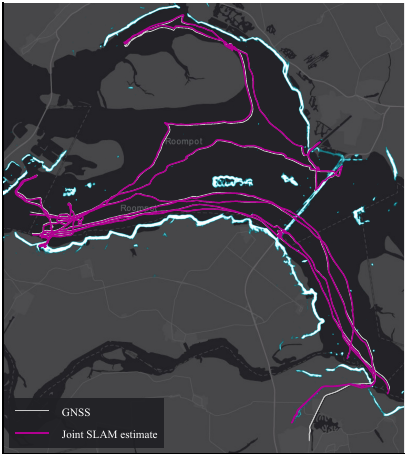}
  \caption{Joint Radar Map of Six Runs, built by SpokeSLAM without GNSS. Run \run{0728} was left out after we had seen the results (see the supplementary material for all runs).
  The cyan glow is the occupancy evidence of the leading edges of the echoes, the magenta lines the estimated
  trajectories and the gray lines GNSS. GNSS is only used for one rigid alignment of the whole map to the chart
  (Esri Dark Gray Canvas). The track that leaves GNSS at the bottom right is the end of run \run{0627} and the start of run \run{0703} in a canal. Correct links tie the two together there, but their odometry disagrees in heading.}
  \label{fig:pooled}
\end{figure}

However, using such a radar for odometry and SLAM is not straightforward. The antenna rotates slowly, at around 0.4
to 0.5\,Hz, so the vessel moves around ten meters and turns by up to tens of degrees during one rotation, which
distorts each scan. The range resolution depends on the range setting, which the operator changes during a trip, from
a few hundred meters in a harbor to tens of kilometers at sea. The echoes are coarse, quantized and cluttered by waves,
rain and other ships. Methods developed for the W-band FMCW radars of cars, such as CFEAR \cite{adolfsson2023cfear}
and DRO \cite{legentil2025dro}, assume a fast rotation, a fixed resolution and scenes of a few hundred meters. We will show in the experiments that DRO does
not carry over to this setting.

For marine X-band radar, LodeStar \cite{jang2024lodestar} combines circular correlation for the rotation with
point-based registration, and it forms the odometry of X-Factor \cite{jang2026xfactor}, the most complete marine X-band
SLAM system to date. It works on Cartesian images at a fixed pixel size, treats a rotation as a snapshot and ignores
the heading sensor.

In this paper, we propose SpokeSLAM, a SLAM system for marine X-band radar that works directly on the raw polar
spokes of the radar, each with its own range, bearing and time. Our system (1) detects echoes along each spoke and compensates
the motion of the vessel during the rotation, (2) estimates the yaw change between rotations from the circular
correlation of azimuth profiles over the range interval that two scans have in common, so that scans at different range settings can be compared, (3) fuses registrations against several keyframes, of surface points and by dense warping of the
raw polar images after acoustic flow, with the inertia of the vessel in a fixed-lag
factor-graph smoother, optionally together with the ship compass whose bias is estimated online, and (4) closes loops
with circular place recognition on a polar descriptor in metric units, metric verification and robust management of
the loop links, after BatSLAM 2.0 \cite{steckel2026batslam2} and RTISSLAM \cite{steckel2026rtisslam}. We evaluate the system on the REFRACT dataset
\cite{steckel2026refract}, recorded during natural boating and fishing trips, and compare it to LodeStar, DRO and KISS-ICP \cite{vizzo2023kissicp}. The code and the
supplementary material are available at \repourl.

\section{Related Work}

Radar odometry and SLAM have mostly been developed for the spinning W-band FMCW radars of cars and mobile robots
\cite{harlow2024survey}. CFEAR
\cite{adolfsson2023cfear} registers oriented surface points against a set of keyframes and compensates the motion
during a sweep, and DRO
\cite{legentil2025dro} registers raw polar intensities with a continuous-time trajectory. Full SLAM systems add place
recognition and a pose graph \cite{hong2022radarslam, adolfsson2023tbv, legentil2026drpogo}, with descriptors such as
Scan Context \cite{kim2018scancontext}, RaPlace \cite{jang2023raplace}, learned
features \cite{saftescu2020kidnapped} and free space \cite{kim2024referee}. These radars rotate at
around 4\,Hz and sense up to a few hundred meters at a fixed resolution, which is not the
case for marine X-band radar.

For ships, Mullane et al.~\cite{mullane2010xband} and Rao et al.~\cite{rao2011adaptive} mapped offshore scenes with
random finite sets, and Bibby and Reid \cite{bibby2010hybrid} estimated a static map together with
moving objects. Han et al.\ used coastlines extracted from marine radar to localize an unmanned surface vehicle in a
prior map \cite{han2016gpsless} and for SLAM \cite{han2019coastal}. Cho and Kim \cite{cho2023occupancy} built an
occupancy grid with a particle filter, and Flemmen et al.~\cite{flemmen2023maritime} tracked features in raw radar data for odometry. On the MOANA
\cite{jang2025moana} and Pohang Canal \cite{chung2023pohang} datasets, LodeStar \cite{jang2024lodestar}, XPRESS
\cite{jang2025xpress} and X-Factor \cite{jang2026xfactor} form the state of the art in marine X-band odometry, place
recognition and SLAM. \ifanon Previous work surveyed predictive modeling of maritime radar data
\cite{Qesaraku2026predictive} and predicted \else In previous work, we surveyed predictive modeling of maritime radar
data \cite{Qesaraku2026predictive} and predicted \fi future X-band radar frames conditioned on the ego-motion of the
vessel \cite{Qesaraku2026predictiveb}, which showed how sparse and cluttered these data are. None of the marine methods
compensates the motion within one rotation, handles changes of the range setting, or estimates the compass error
online. It should be noted that the MOANA and Pohang Canal datasets provide the radar data as Cartesian images, without the
raw spokes and their times, so the motion within one rotation cannot be compensated on them.

Wrong loop closures can destroy a pose graph, and robust back-ends switch them off
\cite{sunderhauf2012switchable, agarwal2013dcs}, check their pairwise consistency \cite{mangelson2018pcm}, or
down-weight them with graduated non-convexity \cite{yang2020gnc}. Multiple sessions can be connected through anchor
nodes \cite{kim2010multiple}. Our loop closure follows BatSLAM 2.0 \cite{steckel2026batslam2} and RTISSLAM \cite{steckel2026rtisslam}, in
which a recognized place adds a link to a robust pose graph, and we manage these links in groups that can be withdrawn.

\section{The REFRACT Radar Dataset}
\label{sec:data}

The REFRACT dataset \cite{steckel2026refract} was recorded between May and July 2026 on an Ocqueteau 645, a small and agile vessel of
6.5\,m, in the Oosterschelde, along the Zeeland coast and offshore in the North Sea. A logger captured the data of a Navico HALO 20
pulse compression X-band radar passively from the network of the vessel, together with GNSS, the heading sensor and
AIS. Each rotation is stored as a polar grid of 2048 spokes by 1024 range bins with 4-bit intensities. The skipper
changes the range setting during the runs, and with it the size of a range bin, from 0.4\,m at the 400\,m setting to 27\,m at the 27.5\,km setting (see the supplementary material for all settings). The antenna turns once every 1.9 to 2.6\,s.

REFRACT is a hard dataset for radar odometry. It was not recorded for SLAM, but during natural boating and fishing
trips, so there are no planned loops, no calibration maneuvers and no fixed range setting. The fishing trips also
contain repeated short drifts over wrecks, which makes the data more complex. The heading
changes by more than 4.3 degrees during one rotation in 10 percent of the rotations and by more than
16.5 degrees in 1 percent of them, with yaw rates of up to 24 degrees per second, which smears an echo at 2\,km range over hundreds of
meters within a single scan. In addition, the range setting changed 162 times over the 13 runs, and 77 times in the nine runs we use.

We use the nine runs in coastal waters and in the estuary, which cover 241\,km and 17.6 hours (see the supplementary
material). The four offshore runs, recorded mostly at range settings of 20\,km and more, are left out, and so is the
docking at the start and end of each run, found with the GNSS speed, where GNSS is not accurate enough to evaluate
an odometry. Apart from this and one range constant (see below), GNSS serves as ground truth only.

Two properties of the data are essential for the odometry. First, the logged bearings are relative to the bow
(head-up), so the radar image turns together with the vessel. Second, the heading comes from a magnetic compass, and
its error is not constant. Between two visits to the same place, it changed by around 3 degrees on run \run{0502} and by
around 18 degrees within five minutes on run \run{0704a}. This error is caused by magnetic deviation, due to the presence of
power lines in the area and to changes in the mounting of the compass. We therefore estimate the
compass error online.

Finally, the logger assembles a rotation from the spokes as they arrive, starting at the bow, and stamps it with the
arrival of the last spoke. Spoke $m \in \{1, \dots, M\}$ of the $M = 2048$ spokes is therefore measured at the following time, relative
to the end of the rotation:
\begin{equation}
  \tau_m = -\left(1 - \frac{m}{M}\right) \cdot T_\mathrm{rot}
  \label{eq:spoketime}
\end{equation}
where $T_\mathrm{rot}$ is the rotation period. This information is lost in Cartesian radar images.

\begin{figure*}[t]
\centering
\begin{tikzpicture}[
  font=\footnotesize,
  >={Stealth[length=1.8mm]},
  img/.style={inner sep=0pt, draw=black!40, line width=0.3pt},
  capt/.style={align=center, text width=30mm, anchor=north, inner sep=1.5pt},
  arr/.style={->, draw=black!70, line width=0.7pt},
  grp/.style={draw=black!30, dashed, rounded corners=3pt, inner sep=4pt},
  lab/.style={font=\footnotesize\bfseries, anchor=south west, inner sep=1pt},
  fac/.style={rectangle, fill=black, minimum size=1.6mm, inner sep=0pt},
  var/.style={circle, draw=black!70, fill=white, minimum size=5.4mm, inner sep=0pt, font=\scriptsize},
  sm/.style={font=\scriptsize, inner sep=1.5pt},
]
\def\H{18.5mm}
\def\dy{-39.5mm}
\begin{scope}[shift={(-24.5mm,0)}]
  \node[minimum width=15mm, minimum height=\H, inner sep=0pt] (s) at (0,0) {};
  \fill[black!15, draw=black!60, line width=0.3pt] (0,4.6mm) -- (1.4mm,2.2mm) -- (1.4mm,-3.2mm) -- (-1.4mm,-3.2mm) -- (-1.4mm,2.2mm) -- cycle;
  \draw[->, line width=0.5pt] (0,0) -- (0,8.6mm) node[sm, right] {$x$};
  \draw[->, line width=0.5pt] (0,0) -- (-6.8mm,0) node[sm, above] {$y$};
  \draw[uamag, line width=0.6pt] (0,0) -- (215:8.2mm) node[sm, pos=0.62, below right, text=black] {$r$};
  \fill[uamag] (215:8.2mm) circle (0.6mm);
  \draw[->, line width=0.4pt] (90:2.6mm) arc (90:215:2.6mm);
  \node[sm] at (150:4.3mm) {$\theta$};
\end{scope}
\node[img] (a) at (0,0) {\includegraphics[height=\H]{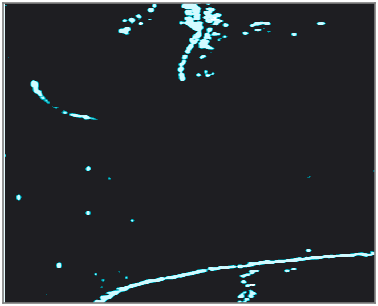}};
\node[img] (b) at (33.5mm,0) {\includegraphics[height=\H]{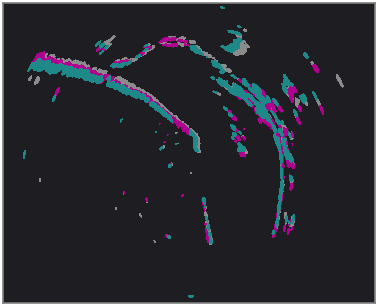}};
\node[img] (c) at (67mm,0) {\includegraphics[height=\H]{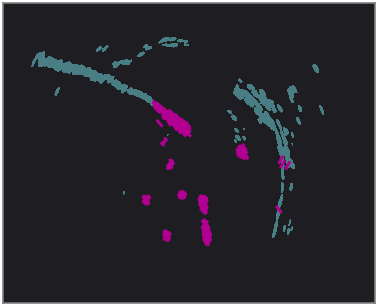}};
\begin{scope}[shift={(113mm,0)}]
  \node[draw=black!40, line width=0.3pt, minimum width=33mm, minimum height=\H, inner sep=0pt] (d) at (0,0) {};
  \node[var] (x0) at (-11mm,0) {$X_{t-1}$};
  \node[var] (x1) at (0,0) {$X_{t}$};
  \node[var] (x2) at (11mm,0) {$X_{t+1}$};
  \node[var] (v1) at (-5.5mm,-6.2mm) {$\vec \xi_{t-1}$};
  \node[var] (b1) at (5.5mm,6.2mm) {$b_t$};
  \node[var, fill=black!8] (xj) at (-5.5mm,6.2mm) {$X_{j}$};
  \node[fac] (f01) at (-5.5mm,0) {};
  \node[fac] (f12) at (5.5mm,0) {};
  \node[fac, fill=uamag] (fr) at (-2.75mm,3.1mm) {};
  \node[fac, fill=uamag] (fc) at (2.75mm,3.1mm) {};
  \draw (x0)--(f01)--(x1) (x1)--(f12)--(x2) (f01)--(v1);
  \draw[uamag] (xj)--(fr)--(x1) (b1)--(fc)--(x1);
\end{scope}
\node[capt, text width=17mm] at (s.south) {Body Frame of a Detection};
\node[capt] at (a.south) {Raw Polar Spokes\\ (Range, Bearing, Time)};
\node[capt] at (b.south) {Per-Spoke Motion Compensation};
\node[capt] at (c.south) {Oriented Surface Points};
\node[capt, text width=33mm] at (d.south) {Fixed-Lag Smoother: Pose, Twist, Compass Bias};
\draw[arr] (a) -- (b);
\draw[arr] (b) -- (c);
\draw[arr] (c) -- node[above, sm, align=center] {Registration\\ to Keyframes} (d);
\coordinate (bus) at ([yshift=9.5mm]a.north);
\draw[arr] (a.north) -- (bus) -| ([xshift=6mm]d.north);
\node[sm, above] at ($(bus)!0.5!(bus -| c.north)$) {Yaw Change from Circular Correlation of Azimuth Profiles};
\draw[arr] ([xshift=-5mm]b.north |- bus) -- ([xshift=-5mm]b.north);
\fill[black!70] ([xshift=-5mm]b.north |- bus) circle (0.45mm);
\draw[arr] ([xshift=-6mm]d.north) -- ++(0,4.5mm) -| node[sm, pos=0.2, above] {Predicted Twist} ([xshift=5mm]b.north);
\node[sm, align=left, anchor=west] (comp) at ([xshift=5mm]d.east) {Ship\\ Compass\\ (Optional)};
\draw[arr] (comp.west) -- (d.east);
\node[img, anchor=west] (e) at ([yshift=\dy]s.west) {\includegraphics[height=\H]{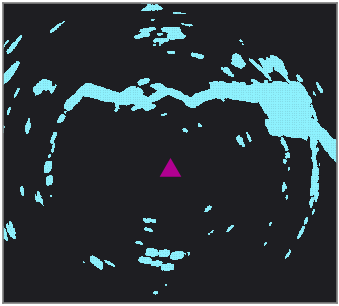}};
\node[img, anchor=east] (h) at ([yshift=\dy]d.east) {\includegraphics[height=\H]{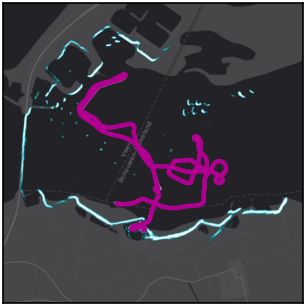}};
\node[img] (f) at ($(e)!0.3333!(h)$) {\includegraphics[height=\H]{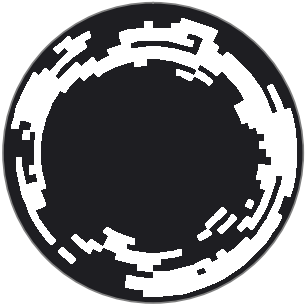}};
\node[img] (g) at ($(e)!0.6667!(h)$) {\includegraphics[height=\H]{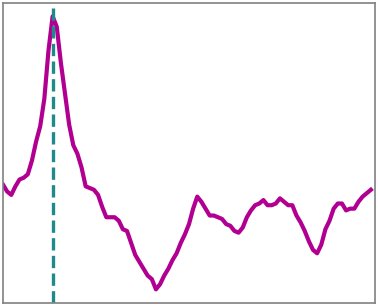}};
\node[capt] at (e.south) {Keyframe Submap\\ (Local Aggregation)};
\node[capt] at (f.south) {Polar Descriptor\\ (Log Rings in Meters)};
\node[capt] at (g.south) {Circular Matching:\\ Similarity and Yaw};
\node[capt, text width=36mm] at (h.south) {Verified Links in a Robust Pose Graph, Occupancy Grid};
\draw[arr] (e) -- (f);
\draw[arr] (f) -- (g);
\draw[arr] (g) -- node[above, sm] {Verification} (h);
\draw[arr] ([yshift=-10.5mm]d.south) -- ++(0,-4mm) -| node[sm, pos=0.25, below] {Odometry} (e.north);
\begin{scope}[on background layer]
  \node[grp, fit={([yshift=14mm]s.north west) ([yshift=-10.5mm]d.south east)}] (g1) {};
  \node[grp, fit={(e.north west) ([yshift=-10.5mm]h.south east)}] (g2) {};
\end{scope}
\node[lab] at (g1.north west) {Radar Odometry};
\node[lab, anchor=south east] at (g2.north east) {Loop Closure and Map};
\end{tikzpicture}
\caption{Overview of the System. The upper row shows real data of run \run{0715} during a turn of 28 degrees within
one rotation, and the lower row real data of run \run{0502}. The detections, expressed in the body frame of the vessel,
are moved to the end of the rotation with the twist predicted by the smoother (three consecutive rotations in gray,
magenta and teal) and summarized as oriented surface points. The smoother fuses registrations, yaw factors, inertia
and, optionally, the compass with its bias $b_t$. The circular correlation of the polar descriptors of two keyframes
gives a similarity and a relative yaw. Verified links enter a robust pose graph, from which an occupancy grid is
rendered (here on Esri World Imagery).}
\label{fig:arch}
\end{figure*}

The logged ranges, i.e., the range of the spoke header spread over the 1024 samples, are too short. Fitting
the first echo of each spoke to the coastline of the chart, without odometry, gives a scale of 1.02. We therefore
multiply all ranges by one constant of 1.025, estimated once with GNSS on run \run{0704b}, for all methods.

\section{Radar Odometry on Raw Polar Spokes}
\label{sec:odometry}

An overview of the system is given in figure \ref{fig:arch}.

\subsection{Detection and Motion Compensation}

For each spoke, we keep all range bins with a 4-bit intensity of 8 or more, beyond a near field of eight bins or
40\,m, whichever is larger, which holds the transmit pulse and the echo of the own vessel. In a body frame with its
$x$ axis towards the bow and its $y$ axis to port (see figure \ref{fig:arch}), a detection at range $r$ on the spoke
with azimuth $\theta$, counted positive towards port, lies at the following position, written in homogeneous
coordinates:
\begin{equation}
  \vec q = \begin{bmatrix} r \cdot \cos(\theta) & r \cdot \sin(\theta) & 1 \end{bmatrix}^T
\end{equation}
at the time $\tau_m$ of its spoke, given by equation \ref{eq:spoketime}. The vessel keeps moving during the rotation,
which we describe by its body twist $\vec \xi = \begin{bmatrix} v_x & v_y & \omega \end{bmatrix}^T$, i.e., its surge
and sway velocities and its yaw rate. Assuming a constant twist during one rotation, the detection is moved to the
body frame at the end of the rotation as follows:
\begin{equation}
  \vec p = \mathcal{E}\left(\tau_m \cdot \vec \xi\right) \cdot \vec q
  \label{eq:deskew}
\end{equation}
where $\mathcal{E}(\cdot)$ is the exponential map of SE(2), which turns a twist integrated over a time interval into the
rigid motion it produces, written as a homogeneous transformation matrix of size $[3 \times 3]$. We write all poses
and rigid motions as such matrices, so that motions are chained by a matrix product and reversed by the matrix inverse.
This compensates the motion in the same way as lidar odometry compensates the motion during a sweep
\cite{zhang2014loam}. The twist is the one that the fixed-lag smoother of section \ref{sec:smoother} predicts for this
rotation, with its yaw rate taken from the yaw change of section \ref{sec:yaw}. The
compensated detections are then grouped into cells of twice the current range bin (at least 3\,m), and each cell with a
line-like distribution of points becomes an oriented surface point, after CFEAR \cite{adolfsson2023cfear}. Because the
cell size follows the range bin, the same parameters are used at all range settings.

\subsection{Yaw from Circular Correlation of Azimuth Profiles}
\label{sec:yaw}

At long range settings, a rotation of 3 degrees moves an echo at 3\,km by more than 150\,m, far outside the
convergence basin of a point-based registration. We therefore estimate the yaw change first, directly on the polar
grid. For each spoke $m$, we sum the detections weighted by their range, which gives the azimuth profile:
\begin{equation}
  a(m) = \sum_{n \in \mathcal{D}_m} r_n
\end{equation}
where $\mathcal{D}_m$ is the set of detections on spoke $m$ within the range interval that both rotations cover, and
$r_n$ is the range of detection $n$, so that far echoes dominate. The yaw change between two rotations is the circular shift with the highest cross-correlation of their
profiles:
\begin{equation}
  \Delta \alpha = \frac{2 \cdot \pi}{M} \cdot \arg\max_{\ell} \sum_{m=1}^{M} a_t(m) \cdot a_{t-1}(m - \ell)
\end{equation}
where $a_t$ and $a_{t-1}$ are the profiles of the current and the previous rotation, $\ell$ is an integer shift in
spokes, and the indices are taken modulo $M$. We compute the correlation with the FFT and refine the peak with a parabola, which gives the yaw change with a resolution below one spoke. Because the profiles cover only the
common range interval, rotations at different range settings can be compared. The shift $\ell$ is limited to 20 degrees per second around the motion prediction, and a peak at the border of this window is rejected. LodeStar \cite{jang2024lodestar}
uses a similar circular correlation on a descriptor of the Cartesian image. When the operator changes the range
setting during a rotation, part of its spokes was recorded with the old setting. We treat such a mixed rotation as
missing data and let the motion model carry the vessel across it.

\subsection{Fixed-Lag Smoother}
\label{sec:smoother}

Even with the yaw change between two rotations known, a single rotation pins down the translation only to one or two range bins at long range
settings, i.e., 10 to 20\,m at the 9.5\,km setting, which is as much as the vessel moves during one rotation. Precise
translation therefore requires longer baselines and the inertia of the vessel. We estimate, for each rotation $t$, the
pose $X_t$ of the vessel, i.e., its position and its yaw $\alpha_t$ as a transformation matrix, and the twist
$\vec \xi_t$ with a factor graph, in which each factor is a residual modeled as zero-mean Gaussian noise. The kinematic
factors link consecutive rotations through the twist:
\begin{equation}
  \vec y^{\,\mathrm{kin}}_t = \mathcal{L}\left(X_t^{-1} \cdot X_{t+1}\right) - \Delta t_t \cdot \vec \xi_t
\end{equation}
where $X_t^{-1} \cdot X_{t+1}$ is the motion of the vessel from rotation $t$ to rotation $t+1$ in the body frame of
rotation $t$, $\mathcal{L}(\cdot)$ is the logarithmic map of SE(2), i.e., the inverse of $\mathcal{E}(\cdot)$, and
$\Delta t_t$ is the time between the two rotations. This residual is zero when the vessel moves from one pose to the
next with the twist $\vec \xi_t$. The inertia of the vessel bounds the change of the twist:
\begin{equation}
  \vec y^{\,\mathrm{in}}_t = \vec \xi_{t+1} - \vec \xi_t
\end{equation}
with standard deviations of the acceleration of 0.15\,m/s$^2$ in surge, 0.1\,m/s$^2$ in sway and 0.5\,deg/s$^2$ in
yaw. The registration factors compare the relative pose of rotation $t$ and a registration keyframe $j$ with the result of a
registration:
\begin{equation}
  \vec y^{\,\mathrm{reg}}_{j,t} = \mathcal{L}\left(Z_{j,t}^{-1} \cdot X_j^{-1} \cdot X_t\right)
\end{equation}
where $X_j^{-1} \cdot X_t$ is the pose of rotation $t$ in the frame of keyframe $j$ according to the current estimate,
and $Z_{j,t}$ is the same relative pose as measured by a robust point-to-line registration of their surface points
\cite{adolfsson2023cfear}, initialized with the motion model and the yaw from the circular correlation. This residual
is zero when the estimate and the registration agree. Its covariance follows from the Hessian of the registration, and
the factor carries a Cauchy kernel, i.e., a robust loss function that grows only logarithmically for large residuals,
so that a failed registration cannot pull the trajectory far. Each rotation is registered against the three
most recent keyframes and against two older keyframes at distances of 10 and 30 percent of the range setting, which
gives baselines of up to a few kilometers. These registration keyframes are taken every 3 percent of the range setting and at
each change of the range setting. Finally, yaw factors constrain the yaw change between consecutive rotations to $\Delta \alpha$,
with a standard deviation of 1 degree. The graph is solved with a fixed-lag smoother in GTSAM \cite{kaess2012isam2}, i.e., each time a rotation is added,
all states of the last 400\,s are optimized together, while older states are marginalized out, which keeps the
computation bounded. The estimate of each rotation right after it has been added, i.e., the estimate a real-time
system has, is the odometry output we evaluate.

\subsection{Dense Warping of the Raw Polar Images}

The surface points keep only the strongest, line-like echoes. To also use the weaker echoes, each rotation is also compared with
the same keyframes directly on the raw polar images, in the spirit of acoustic flow
\cite{peremans2014acousticflow, steckel2017acousticflow}. A static reflector seen on spoke $m$ of rotation $t$ at body
position $\vec q$ is seen in keyframe $j$ at the following position:
\begin{equation}
  \vec q\,' = \mathcal{E}\left(-\tau_{m'} \cdot \vec \xi_j\right) \cdot Z_{j,t} \cdot
  \mathcal{E}\left(\tau_m \cdot \vec \xi_t\right) \cdot \vec q
  \label{eq:warp}
\end{equation}
where $\tau_{m'}$ is the time of the keyframe spoke $m'$ on which the reflector appears, found by two fixed-point
iterations on the warped azimuth, so that the motion during both rotations is part of the model. Warping the polar image $I_j$ of the keyframe with equation \ref{eq:warp} predicts the
image $I_t$ of the current rotation, and the relative pose follows from the robust intensity difference:
\begin{equation}
  \hat{Z}_{j,t} = \arg\min_{Z} \sum_{n} \rho\left(I_t(\theta_n, r_n) - I_j\left(\theta'_n, r'_n\right)\right)
\end{equation}
where $(\theta'_n, r'_n)$ is sample $n$ warped with equation \ref{eq:warp} and $\rho(\cdot)$ is the Huber loss. We
solve it with Gauss-Newton on the GPU, coarse to fine on blurred images of 512 azimuths and 1024 range samples, and
add the result as a second registration factor, whose covariance follows from the Gauss-Newton Hessian. Because both
registration factors of a keyframe pair come from the same two rotations, both covariances are doubled, a conservative correction for their correlation. For
consecutive rotations, equation \ref{eq:warp} reduces to acoustic flow, but at long range settings the vessel then
moves less than a range bin, so we warp against keyframes only.

\subsection{Compass with Online Bias}

When the compass is used, each rotation gets an extra scalar state, the compass bias $b_t$. The compass heading $h_t$
is then modeled as follows:
\begin{equation}
  h_t = \alpha_t + b_t + \eta_t
\end{equation}
where $\eta_t$ is zero-mean Gaussian noise with a standard deviation of 1 degree, and the factor carries a Huber kernel
against sudden disturbances. The bias follows a random walk:
\begin{equation}
  b_{t+1} = b_t + w_t
\end{equation}
in which $w_t$ is zero-mean Gaussian with variance $\sigma_b^2 \cdot \Delta t_t$ and $\sigma_b$ is
$0.1\,\mathrm{deg}/\sqrt{\mathrm{s}}$. The bias thus follows slowly changing magnetic disturbances, while the radar dominates
the short-term yaw changes. Without GNSS, only the sum of the yaw and the bias is observable. The yaw of the first pose
is therefore fixed to the first compass reading and the bias starts at zero.

\section{Loop Closure using Circular Place Recognition}
\label{sec:loops}

The loop closure corrects the drift of the odometry when the vessel returns to a place it has seen before, and follows
BatSLAM 2.0 \cite{steckel2026batslam2} and RTISSLAM \cite{steckel2026rtisslam}.

\subsection{Keyframe Submaps and Polar Descriptor}

Map keyframes are taken every 100\,m of travel or 15 degrees of turn. Each holds a submap, i.e., the
motion-compensated detections of the six rotations before and after it, stacked in its body frame. From the submap, we
compute a polar descriptor, the occupancy of 24 rings spaced logarithmically between 40\,m and 6\,km and of 90
azimuth sectors. Because the rings are defined in meters, keyframes at different range settings can be compared on
the rings they have in common.

\subsection{Circular Place Recognition}

Each new map keyframe is compared to all map keyframes that lie more than 300\,s and 1.5\,km of path back, and to more
recent ones (at least 60\,s and 300\,m back) when the path sailed since is more than twice their distance in the
odometry. As in the odometry, a circular cross-correlation over azimuth, summed over the common rings, gives in one FFT
both a similarity and the relative yaw. The similarity is not normalized to one (a descriptor matched with itself gives
around 2), and we set its threshold empirically to 0.35. Up to five candidates above this threshold are verified
metrically, starting with the most similar one, until one is accepted. The translation of a candidate follows from the
FFT cross-correlation of the two submaps within 400\,m, accepted when the peak stands at least four standard deviations
above the median, and is refined by point-to-line registration, accepted when at least a quarter of the surface points
have an inlier match. The registration hardly changes the yaw, so a loop link keeps the yaw resolution of the
circular match, i.e., 4 degrees.

\subsection{Robust Loop Closure}

Accepted links of consecutive keyframes that imply the same pose of the vessel, within 60\,m and 5 degrees, form one
hypothesis, which becomes a group of links in the pose graph, as in BatSLAM 2.0. A group
enters as tentative once its links come from at least two query submaps that share no rotation, is removed when
its links do not fit the current estimate, is audited periodically by graduated non-convexity \cite{yang2020gnc}, and
is withdrawn for good when it ends with fewer than three links. The odometry between keyframes enters with a
standard deviation of 0.6\,m per square root of a meter, and across a recording gap with 1\,km. The thresholds of the
loop closure were tuned on run \run{0502} and kept for all other runs. The rule of two query submaps was added later, after we had seen the results on run \run{0715}.

\section{Experiments}
\label{sec:experiments}

\subsection{Setup and Baselines}

All methods process the runs in time order, one rotation after the other, as a real-time system would. SpokeSLAM is
implemented in Python with GTSAM \cite{kaess2012isam2}. We report our odometry with the radar only and
with the compass. As baselines, we use LodeStar \cite{jang2024lodestar}, which is the odometry of X-Factor
\cite{jang2026xfactor} and the state of the art for marine X-band radar, DRO \cite{legentil2025dro}, a direct method on
raw polar radar data, and KISS-ICP \cite{vizzo2023kissicp}, a generic point-cloud odometry with motion compensation.
We ported their public code to a command-line build without ROS and left the algorithms and their default parameters
unchanged. All methods receive the calibrated ranges. LodeStar receives head-up Cartesian images of 2048 by 2048
pixels at the pixel size of its paper (2.71\,m), which cover up to 2.8\,km of each rotation. Because this crop hides
most of the scene at long range settings, we also run LodeStar on images whose pixel size follows the range setting of
each rotation, which we call the adaptive LodeStar, with its points scaled back to the length unit of the 2.71\,m
images so that all its metric parameters keep their values. A third variant with one pixel size per run is reported in the supplementary
material. DRO receives our polar grid resampled to its range resolution, with the spoke times of equation
\ref{eq:spoketime}, and KISS-ICP our detections with their spoke times. As both are tuned for scenes of around 100\,m, we fed them lengths divided by one fixed factor for all runs
(23\,m for DRO and 28\,m for KISS-ICP), so that their default parameters apply. Run \run{0704b} and the first 450 rotations
of run \run{0703} served for the development of our odometry.

We evaluate the trajectories against GNSS with two metrics. The absolute trajectory error (ATE) is the root mean
square position error after a rigid 2D alignment of the whole trajectory to GNSS. The drift is the mean displacement
error over all segments of 1\,km of GNSS path, relative to the segment length, computed in the aligned frame, with a
segment starting at every fifth rotation. Segments recorded below 1\,m/s are left out of the drift, as GNSS noise
dominates there.

\subsection{Odometry}

\begin{figure}[t]
  \centering
  \includegraphics[width=0.76\columnwidth]{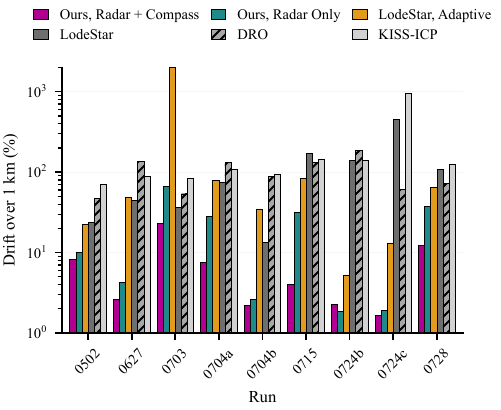}
  \caption{Comparison of the Odometry Drift on the Nine Runs. Drift is the mean displacement error over segments of
  1\,km, on a log scale (the adaptive LodeStar on run \run{0703} exceeds the plot). LodeStar with one pixel size per run is not shown.}
  \label{fig:drift}
\end{figure}

The drift of all methods is compared in figure \ref{fig:drift}. Our odometry with the compass has both a lower drift and a lower ATE than all
baselines on all nine runs, with a median drift of 4.0 percent per kilometer compared to 49 to 108
percent for the baselines. It is also the only method whose drift stays below 30 percent per kilometer on
each run, which we call keeping track. With the radar only, our odometry has a lower drift than all baselines on seven of the nine runs. The exceptions are run \run{0502}, where LodeStar with one pixel size per run has a similar drift, and run \run{0703}, where the original LodeStar drifts less. The adaptive LodeStar is the baseline with the lowest drift on three runs, but it loses track on six of the nine runs. The values of all methods on each run are listed in the supplementary material.

It should be noted that our odometry is sensitive to rounding, as the same code and data give different trajectories on two machines. On run \run{0715}, the longest one, the ATE is 270\,m on the machine used for all results, 150\,m on a second one, and between 133 and 234\,m in ten repetitions with random changes in the last bits of the detections, so the 270\,m that we report is high. Run \run{0728} is the most sensitive one, with an ATE between 262 and 1398\,m in ten repetitions, so the results that rest on this run alone are uncertain. With the compass, our odometry has a lower ATE than all baselines in all 90 repetitions on the nine runs, with a smallest margin of 3 percent on run \run{0502} (see the supplementary material).

\begin{table}[t]
\centering
\caption{Ablation of the odometry. Each row removes one part of the full system. Mean drift over 1\,km and mean ATE over six runs, see the supplementary material for each run.}
\label{tab:ablation}
\begin{tabular}{lrr}
\toprule
Variant & Drift (\%) & ATE (m) \\
\midrule
Full system (radar + compass) & 5.8 & 302 \\
No dense warping & 10.9 & 345 \\
No per-spoke motion compensation & 7.8 & 514 \\
No yaw from circular correlation & 34.7 & 1168 \\
Only the last keyframe & 7.0 & 237 \\
No inertia factors & 11.4 & 720 \\
Compass with bias held at zero & 4.2 & 115 \\
No compass (radar only) & 14.1 & 1006 \\
\bottomrule
\end{tabular}
\end{table}

For the ablation study, we removed one part at a time, on six runs that cover the harbor, the estuary and the coast (table \ref{tab:ablation}). The yaw from the circular
correlation matters most, as without it the mean drift rises from 5.8 to 34.7 percent per kilometer. Without the compass,
the inertia factors or the dense warping, the mean drift is 1.9 to 2.4 times that of the full system, while the per-spoke
motion compensation has a smaller effect on these runs, which comes mostly from run \run{0728}. Holding the compass bias at
zero gives the lowest mean drift and mean ATE of all variants, which we discuss in section \ref{sec:discussion}.

Our odometry needed a median of 1.4\,s (radar only) and 1.6\,s (with compass) per rotation, with 18
runs started together on one machine. With the compass, this is below the rotation period on six of the nine runs (see the supplementary material).

\subsection{Loop Closure}

\begin{table}[t]
\centering
\caption{Loop closure on the nine runs. ATE over the keyframes only (m), before and after loop closure, and links as correct/wrong/not scored (2D position error below 50\,m).}
\label{tab:slam}
\begin{tabular}{lrrrr}
\toprule
Run & ATE odom. & ATE SLAM & Accepted & Active \\
\midrule
0502 & 197 & 25 & 124/0/0 & 118/0/0 \\
0627 & 67 & 67 & 5/7/0 & 0/0/0 \\
0703 & 558 & 558 & 5/8/0 & 0/0/0 \\
0704a & 346 & 117 & 45/1/12 & 26/0/5 \\
0704b & 68 & 68 & 8/0/0 & 0/0/0 \\
0715 & 269 & 294 & 45/1/1 & 34/0/0 \\
0724b & 26 & 26 & 0/0/0 & 0/0/0 \\
0724c & 24 & 24 & 0/0/0 & 0/0/0 \\
0728 & 1289 & 1290 & 7/0/0 & 7/0/0 \\
\bottomrule
\end{tabular}
\end{table}

\begin{figure*}[t]
  \centering
  \includegraphics[width=0.52\textwidth]{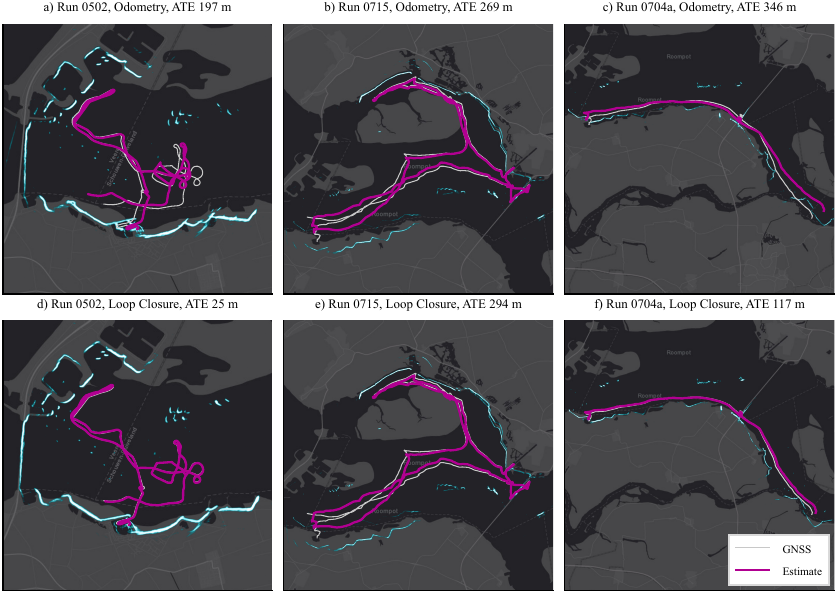}
  \caption{Radar Maps and Trajectories Before and After Loop Closure for the Three Runs with the Most Revisits, on Esri
  Dark Gray Canvas. The upper row uses the odometry poses and the lower row the poses after loop closure. The cyan
  glow is the occupancy evidence rendered from the leading edges of the echoes, the magenta line the estimated
  trajectory and the gray line GNSS.}
  \label{fig:slamgrid}
\end{figure*}

The loop closure, the relocalization and the joint map all use the odometry with the compass. The results of the loop closure are listed in table \ref{tab:slam}, and figure \ref{fig:slamgrid} shows the maps
of the three runs with the most revisits. A loop link is counted as correct when the position of the query keyframe that follows from the link lies within
50\,m of its GNSS position, after a rigid alignment of the track around the older keyframe to GNSS (see the supplementary
material). Of the 269 accepted loop links, 17 are wrong, and the rules for the groups kept all of them out of the final
graph.

Loop closure does not improve each run. On run \run{0502}, which crosses its own track many times, the ATE drops from 197 to
25\,m (figure \ref{fig:slamgrid}, panels a and d). On run \run{0704a}, the links connect passes along the same corridor and
the ATE drops from 346 to 117\,m, although most of this gain rests on a single group of links that was only just kept.
On run \run{0715}, the longest run with 60\,km, the active links are also precise, but the ATE does not drop, and even rises
slightly for this odometry (panels b and e). All active links lie in the middle of the run, while the largest errors
are at the start and the end of the run, in the lower left part of the map. The vessel returns there to the area of
the start, but the place recognition found no link, so the drift between both remains. On run \run{0728}, the active links
hardly change the ATE, as the heading drifts after the last revisit. On the other five runs, the vessel never returns
to a known place or no accepted link remains active.

It should be noted that the place recognition misses many revisits, within a run and between runs (see the
supplementary material and section \ref{sec:joint}).

\subsection{Relocalization in the Map of Another Run}

To test the relocalization of a vessel without any prior position, i.e., the kidnapped boat, we use the four runs that
share the route through the Oosterschelde (\run{0627}, \run{0703}, \run{0704a} and \run{0704b}). Each keyframe of a query run is matched
against all keyframes of the map of another run with the place recognition and verification of section
\ref{sec:loops}, with the translation search widened to 12 percent of the common range (400\,m to 1.5\,km). A
relocalization is declared after three consecutive
matches that imply the same pose in the map, within 60\,m and 5 degrees. The matches are scored in the same way as the loop links. We start the query run at every fifth keyframe, use
only the matches after that start, and record the distance sailed until the first relocalization.

The results of all twelve pairs are listed in the supplementary material. Of the 461 accepted matches, 443 are correct.
All 217 relocalizations are correct. Half of the 807 start points relocalize within 6.6\,km, 43 percent within 5\,km, and 16 percent never do before the run ends. These results rest on only 76 different relocalizations, and in three pairs almost entirely on a single one. For run \run{0704a} in the map of \run{0703}, only 10 percent
of the start points relocalize at all.

\subsection{Joint Map of All Runs}
\label{sec:joint}

Finally, we combined all runs into one map without GNSS. The keyframes of each run are matched against those of all
earlier runs, a run is placed through its first three links that agree (see the supplementary material), and all keyframes then enter one pose graph, in which each run is held together by its own odometry and active loop links, and all links are weighted by graduated non-convexity \cite{yang2020gnc}. Of all nine runs, seven connect into one map, with 96 percent of all keyframes, while the short runs \run{0724b} and \run{0724c} were not placed, as the place recognition found no link for them (see the supplementary material). Of the 490 links between runs, 475 are correct. After one rigid alignment to GNSS, the ATE is
993\,m, as run \run{0728} is only attached by five correct links near its start. After we had seen this, we also solved the map without this run, with an ATE of 137\,m for the other six. This rests on two links of run \run{0715}, without which it doubles to 273\,m. The joint solution also distorts run \run{0627} (see the supplementary material). Figure \ref{fig:pooled} shows the map
without run \run{0728}.

\section{Discussion}
\label{sec:discussion}

Without the dense warping or the per-spoke motion compensation, the mean drift in the ablation was higher, but the odometry still kept track on each
of these six runs (see the supplementary material).

The heading remains an important limitation of our odometry. Without GNSS, only the radar and the compass measure the yaw, and
with a random walk, the bias can also absorb a slow yaw drift of the radar. The estimated bias reaches around $-100$ degrees on run \run{0728} and $-73$ degrees on run \run{0703}, which is not plausible for a compass. Holding the bias at zero was best on average in the ablation, but over all nine runs it raised the ATE on four runs, by up to 97 percent, and lowered it on four others, by up to 85 percent (see the supplementary material). We also tested a model that pulls the bias back to its start value, with an acceptance rule fixed before the test (see the supplementary material). With a standard deviation of 8 degrees, we rejected it, as it
raised the ATE on runs \run{0703}, \run{0704a}, \run{0715} and \run{0728} by a factor of 2.5 to 3.1.

Our evaluation leaves the four offshore runs of the dataset out. Most of their rotations were recorded at range
settings of 20\,km and more, where few static echoes are in view and other ships dominate the scene, so they require the detection of moving targets. In
harbors at the shortest settings, the polar descriptor produced wrong candidates, which the rules for the groups kept out of the
final graph, together with the correct links on run \run{0703}. Finally, the overlap between runs is limited, so the evaluation of the
relocalization in the map of another run is preliminary.

\section{Conclusion}

In this paper, we have proposed SpokeSLAM, a GNSS-denied SLAM system for marine X-band radar that works on the raw
polar spokes of the radar. Together with the ship compass, whose error is estimated online, its odometry
keeps track on all nine runs, with a lower drift and ATE than LodeStar, DRO and
KISS-ICP. In the ablation on six runs, the yaw from the circular correlation had the largest effect on the drift. Without the per-spoke motion compensation
or the dense warping, the odometry still kept track on these runs, but with a higher mean drift. Loop closures managed in groups and circular place recognition reduced the error on two of the runs that revisit places, but not on the longest one. In the map of another run, half of the start
points relocalize within 6.6\,km, 16 percent never do before the run ends, and no first relocalization is at a wrong place. In future
research, we will detect moving vessels and add an inertial measurement unit.

\section*{Acknowledgment}

In accordance with the IEEE policy on the use of artificial intelligence, we disclose that the AI models Claude Opus
5.5 and Claude Fable 5.2 (Anthropic) and Astra 6.3 (OpenAI) were used for the software, the experiments, the figures
and the drafting of the text. All results and the text were checked by the \ifanon authors, who take \else author, who
takes \fi full responsibility for the content of this paper.


\begin{thebibliography}{10}
\providecommand{\url}[1]{#1}
\csname url@samestyle\endcsname
\providecommand{\newblock}{\relax}
\providecommand{\bibinfo}[2]{#2}
\providecommand{\BIBentrySTDinterwordspacing}{\spaceskip=0pt\relax}
\providecommand{\BIBentryALTinterwordstretchfactor}{4}
\providecommand{\BIBentryALTinterwordspacing}{\spaceskip=\fontdimen2\font plus
\BIBentryALTinterwordstretchfactor\fontdimen3\font minus
  \fontdimen4\font\relax}
\providecommand{\BIBforeignlanguage}[2]{{%
\expandafter\ifx\csname l@#1\endcsname\relax
\typeout{** WARNING: IEEEtran.bst: No hyphenation pattern has been}%
\typeout{** loaded for the language `#1'. Using the pattern for}%
\typeout{** the default language instead.}%
\else
\language=\csname l@#1\endcsname
\fi
#2}}
\providecommand{\BIBdecl}{\relax}
\BIBdecl

\bibitem{dagdilelis2022cyber}
D.~Dagdilelis \emph{et~al.}, ``{Cyber-resilience for marine navigation by
  information fusion and change detection},'' \emph{Ocean Engineering}, vol.
  266, p. 112605, Dec. 2022.

\bibitem{jang2026xfactor}
H.~Jang and H.~Kim, ``{X-Factor: Maritime X-Band Radar SLAM With Hierarchical
  Loop Closure},'' \emph{IEEE Robotics and Automation Letters}, pp. 1--8, 2026.

\bibitem{adolfsson2023cfear}
D.~Adolfsson \emph{et~al.}, ``{Lidar-Level Localization With Radar? The CFEAR
  Approach to Accurate, Fast, and Robust Large-Scale Radar Odometry in Diverse
  Environments},'' \emph{IEEE Transactions on Robotics}, vol.~39, no.~2, pp.
  1476--1495, Apr. 2023.

\bibitem{legentil2025dro}
C.~L. Gentil \emph{et~al.}, ``{DRO: Doppler-Aware Direct Radar Odometry},'' in
  \emph{Proc. Robotics: Science and Systems (RSS)}.\hskip 1em plus 0.5em minus
  0.4em\relax arXiv, 2025.

\bibitem{jang2024lodestar}
H.~Jang \emph{et~al.}, ``{LodeStar: Maritime Radar Descriptor for Semi-Direct
  Radar Odometry},'' \emph{IEEE Robotics and Automation Letters}, vol.~9,
  no.~2, pp. 1684--1691, Feb. 2024.

\bibitem{steckel2026batslam2}
J.~Steckel, ``{BatSLAM} 2.0: Sequence-verified sonar place recognition in a
  robust pose graph,'' arXiv preprint arXiv:2609.40085, 2026.

\bibitem{steckel2026rtisslam}
------, ``{RTISSLAM}: In-air imaging sonar {SLAM} using a robust pose graph and
  occupancy grid mapping,'' arXiv preprint arXiv:2610.18479, 2026.

\bibitem{steckel2026refract}
J.~Steckel and B.~Qesaraku, ``{REFRACT}: Marine radar dataset,'' 2026.

\bibitem{vizzo2023kissicp}
I.~Vizzo \emph{et~al.}, ``{KISS-ICP: In Defense of Point-to-Point ICP --
  Simple, Accurate, and Robust Registration If Done the Right Way},''
  \emph{IEEE Robotics and Automation Letters}, vol.~8, no.~2, pp. 1029--1036,
  Feb. 2023.

\bibitem{harlow2024survey}
K.~Harlow \emph{et~al.}, ``{A New Wave in Robotics: Survey on Recent MmWave
  Radar Applications in Robotics},'' \emph{IEEE Transactions on Robotics},
  vol.~40, pp. 4544--4560, 2024.

\bibitem{hong2022radarslam}
Z.~Hong \emph{et~al.}, ``{RadarSLAM: A robust simultaneous localization and
  mapping system for all weather conditions},'' \emph{The International Journal
  of Robotics Research}, vol.~41, no.~5, pp. 519--542, Apr. 2022.

\bibitem{adolfsson2023tbv}
D.~Adolfsson \emph{et~al.}, ``{TBV Radar SLAM -- Trust but Verify Loop
  Candidates},'' \emph{IEEE Robotics and Automation Letters}, vol.~8, no.~6,
  pp. 3613--3620, Jun. 2023.

\bibitem{legentil2026drpogo}
C.~L. Gentil \emph{et~al.}, ``{Dr-PoGO: Direct Radar Pose-Graph
  Optimization},'' 2026, accepted at IEEE ICRA 2026.

\bibitem{kim2018scancontext}
G.~Kim and A.~Kim, ``{Scan Context: Egocentric Spatial Descriptor for Place
  Recognition Within 3D Point Cloud Map},'' in \emph{2018 IEEE/RSJ
  International Conference on Intelligent Robots and Systems (IROS)}.\hskip 1em
  plus 0.5em minus 0.4em\relax IEEE, Oct. 2018, pp. 4802--4809.

\bibitem{jang2023raplace}
H.~Jang, M.~Jung, and A.~Kim, ``{RaPlace: Place Recognition for Imaging Radar
  using Radon Transform and Mutable Threshold},'' in \emph{2023 IEEE/RSJ
  International Conference on Intelligent Robots and Systems (IROS)}.\hskip 1em
  plus 0.5em minus 0.4em\relax IEEE, Oct. 2023, pp. 11\,194--11\,201.

\bibitem{saftescu2020kidnapped}
S.~Saftescu \emph{et~al.}, ``{Kidnapped Radar: Topological Radar Localisation
  using Rotationally-Invariant Metric Learning},'' in \emph{2020 IEEE
  International Conference on Robotics and Automation (ICRA)}.\hskip 1em plus
  0.5em minus 0.4em\relax IEEE, May 2020, pp. 4358--4364.

\bibitem{kim2024referee}
H.~Kim \emph{et~al.}, ``{ReFeree: Radar-Based Lightweight and Robust
  Localization Using Feature and Free Space},'' \emph{IEEE Robotics and
  Automation Letters}, vol.~9, no.~12, pp. 11\,042--11\,049, Dec. 2024.

\bibitem{mullane2010xband}
J.~Mullane \emph{et~al.}, ``{X-band radar based SLAM in Singapore’s off-shore
  environment},'' in \emph{2010 11th International Conference on Control
  Automation Robotics \& Vision}.\hskip 1em plus 0.5em minus 0.4em\relax IEEE,
  Dec. 2010, pp. 398--403.

\bibitem{rao2011adaptive}
A.~Rao \emph{et~al.}, ``{SLAM with adaptive noise tuning for the marine
  environment},'' in \emph{OCEANS 2011 IEEE - Spain}.\hskip 1em plus 0.5em
  minus 0.4em\relax IEEE, Jun. 2011, pp. 1--6.

\bibitem{bibby2010hybrid}
C.~Bibby and I.~Reid, ``{A hybrid SLAM representation for dynamic marine
  environments},'' in \emph{2010 IEEE International Conference on Robotics and
  Automation}.\hskip 1em plus 0.5em minus 0.4em\relax IEEE, May 2010, pp.
  257--264.

\bibitem{han2016gpsless}
J.~Han \emph{et~al.}, ``{GPS-less Coastal Navigation using Marine Radar for USV
  Operation},'' \emph{IFAC-PapersOnLine}, vol.~49, no.~23, pp. 598--603, 2016.

\bibitem{han2019coastal}
J.~Han, Y.~Cho, and J.~Kim, ``{Coastal SLAM With Marine Radar for USV Operation
  in GPS-Restricted Situations},'' \emph{IEEE Journal of Oceanic Engineering},
  vol.~44, no.~2, pp. 300--309, Apr. 2019.

\bibitem{cho2023occupancy}
H.~Cho and J.~Kim, ``{Marine Radar-based Coastal SLAM with Occupancy Grid
  Mapping},'' in \emph{OCEANS 2023 - Limerick}.\hskip 1em plus 0.5em minus
  0.4em\relax IEEE, Jun. 2023, pp. 1--5.

\bibitem{flemmen2023maritime}
H.~D. Flemmen \emph{et~al.}, ``{Maritime radar odometry inspired by visual
  odometry},'' in \emph{2023 26th International Conference on Information
  Fusion (FUSION)}.\hskip 1em plus 0.5em minus 0.4em\relax IEEE, Jun. 2023, pp.
  1--8.

\bibitem{jang2025moana}
H.~Jang \emph{et~al.}, ``{MOANA: Multi-radar dataset for maritime odometry and
  autonomous navigation application},'' \emph{The International Journal of
  Robotics Research}, vol.~45, no.~2, pp. 193--203, Jul. 2025.

\bibitem{chung2023pohang}
D.~Chung \emph{et~al.}, ``{Pohang canal dataset: A multimodal maritime dataset
  for autonomous navigation in restricted waters},'' \emph{The International
  Journal of Robotics Research}, vol.~42, no.~12, pp. 1104--1114, Aug. 2023.

\bibitem{jang2025xpress}
H.~Jang \emph{et~al.}, ``{XPRESS: X-Band Radar Place Recognition via Elliptical
  Scan Shaping},'' \emph{IEEE Robotics and Automation Letters}, vol.~10,
  no.~12, pp. 13\,121--13\,128, Dec. 2025.

\bibitem{Qesaraku2026predictive}
B.~Qesaraku and J.~Steckel, ``{Predictive Modeling of Maritime Radar Data Using
  Transformers: A Survey and Research Agenda},'' \emph{Journal of Marine
  Science and Engineering}, vol.~14, no.~3, p. 319, 2026.

\bibitem{Qesaraku2026predictiveb}
------, ``{Predictive Modelling of Maritime Radar Data Using Transformer
  Architecture},'' \emph{Journal of Marine Science and Engineering}, vol.~14,
  no.~16, p. 1482, 2026.

\bibitem{sunderhauf2012switchable}
N.~Sunderhauf and P.~Protzel, ``{Switchable constraints for robust pose graph
  SLAM},'' in \emph{2012 IEEE/RSJ International Conference on Intelligent
  Robots and Systems}.\hskip 1em plus 0.5em minus 0.4em\relax IEEE, Oct. 2012,
  pp. 1879--1884.

\bibitem{agarwal2013dcs}
P.~Agarwal \emph{et~al.}, ``{Robust map optimization using dynamic covariance
  scaling},'' in \emph{2013 IEEE International Conference on Robotics and
  Automation}.\hskip 1em plus 0.5em minus 0.4em\relax IEEE, May 2013, pp.
  62--69.

\bibitem{mangelson2018pcm}
J.~G. Mangelson \emph{et~al.}, ``{Pairwise Consistent Measurement Set
  Maximization for Robust Multi-Robot Map Merging},'' in \emph{2018 IEEE
  International Conference on Robotics and Automation (ICRA)}.\hskip 1em plus
  0.5em minus 0.4em\relax IEEE, May 2018, pp. 2916--2923.

\bibitem{yang2020gnc}
H.~Yang \emph{et~al.}, ``{Graduated Non-Convexity for Robust Spatial
  Perception: From Non-Minimal Solvers to Global Outlier Rejection},''
  \emph{IEEE Robotics and Automation Letters}, vol.~5, no.~2, pp. 1127--1134,
  Apr. 2020.

\bibitem{kim2010multiple}
B.~Kim \emph{et~al.}, ``{Multiple relative pose graphs for robust cooperative
  mapping},'' in \emph{2010 IEEE International Conference on Robotics and
  Automation}.\hskip 1em plus 0.5em minus 0.4em\relax IEEE, May 2010, pp.
  3185--3192.

\bibitem{zhang2014loam}
J.~Zhang and S.~Singh, ``{LOAM: Lidar Odometry and Mapping in Real-time},'' in
  \emph{Robotics: Science and Systems X}, ser. RSS2014.\hskip 1em plus 0.5em
  minus 0.4em\relax Robotics: Science and Systems Foundation, Jul. 2014.

\bibitem{kaess2012isam2}
M.~Kaess \emph{et~al.}, ``{iSAM2: Incremental smoothing and mapping using the
  Bayes tree},'' \emph{The International Journal of Robotics Research},
  vol.~31, no.~2, pp. 216--235, Dec. 2011.

\bibitem{peremans2014acousticflow}
H.~Peremans and J.~Steckel, ``{Acoustic Flow for Robot Motion Control},'' in
  \emph{Proc. IEEE International Conference on Robotics and Automation (ICRA)},
  2014, pp. 316--321.

\bibitem{steckel2017acousticflow}
J.~Steckel and H.~Peremans, ``{Acoustic Flow-Based Control of a Mobile Platform
  Using a 3D Sonar Sensor},'' \emph{IEEE Sensors Journal}, vol.~17, no.~10, pp.
  3131--3141, 2017.

\end{thebibliography}
\end{document}